\pdfoutput=1
\documentclass[final]{clv2025}

\jvol{vv}
\jnum{nn}
\jyear{2026}
\jname{}
\jinfo{}
\renewcommand{\footmark}{}

\dochead{Position Paper}

\usepackage{color}   %
\usepackage{amsmath}
\usepackage{amssymb}
\usepackage{stmaryrd}
\usepackage{enumerate}
\usepackage{booktabs}

\newcommand{\refsec}[1]{Section~\ref{sec:#1}}
\newcommand{\refsubsec}[1]{Subsection~\ref{subsec:#1}}

\usepackage{iftex}
\ifLuaTeX
  \usepackage{newunicodechar}
  \newunicodechar{–}{\textendash}
  \newunicodechar{—}{\textemdash}
  \newunicodechar{‘}{\textquoteleft}
  \newunicodechar{’}{\textquoteright}
  \newunicodechar{“}{\textquotedblleft}
  \newunicodechar{”}{\textquotedblright}
\fi

\runningtitle{LLMs and Formal Grammar}
\runningauthor{D.~Bekki}

\begin{document}

\title{LLMs and Formal Grammar}

\author{Daisuke Bekki}
\affilblock{
  \affil{
  Ochanomizu University\\
  \quad 2-1-1 Otsuka, Bunkyo-ku, Tokyo 112-8610, Japan
  \\\quad \email{bekki@is.ocha.ac.jp}
  }
}

\maketitle

\begin{abstract}
Do large language models (LLMs) genuinely understand language, or are they merely stochastic parrots? We take the position that this is a false dichotomy. Externally, the token-generation process of an LLM is faithfully described as a finite automaton; internally, we argue, the Transformer is best understood as implementing a \textit{bounded} parser for context-free grammars (CFGs).
We defend this position by drawing together four methodologically independent lines of evidence: complexity-theoretic bounds on Transformers with and without Chain-of-Thought, formal learning theory for CFGs and multiple CFGs, a mechanistic account of CFG parsing via Rotary Position Embedding, and behavioral results---although not conclusive---on the limited generalization of Transformers to MCFG-recognizable languages.
We then sketch the research program that the hypothesis defines: each aspect on which it is deliberately silent---the semantic and pragmatic computation that would accompany such parsing, the empirical verification of the parsing mechanism in production-scale LLMs, the possibility of raising the CFG ceiling to mildly context-sensitive grammars, and the asymmetry between comprehension and generation---opens a problem of its own.
\end{abstract}

\section{Introduction: LLMs' Capacity for Language Understanding}
\label{sec:Intro}%
The relationship between linguistics and natural language processing (or artificial intelligence in a broader sense) has undergone a profound transformation over the past few years, roughly since 2023. At the core of this transformation lies the rapid and far-reaching evolution of large language models (LLMs). Do LLMs truly understand human language? If so, will the theory of LLMs supplant linguistics, which is the theory of human language? Furthermore, if this is the case (or even if it is not), how are linguistics and LLMs to be positioned relative to one another? 

The concept of a ``language model'' and its nomenclature originate from a perspective that regards language used in society (E-language, in Chomskyan terms) as something \textit{stochastically generated}---in other words, generated by a ``probabilistic model'' akin to a roll of the dice. A ``probabilistic model'' predicts the probability of an event (or what is deemed an event) by treating the subject matter as a probability space. %
In the case of a ``language model,'' the basic event is the occurrence of an individual token, and the occurrence of a contiguous sequence of $n$ tokens is the product of $n$ such events. Consequently, given a sequence of tokens generated up to a certain point, the generation of the next token can be expressed as a conditional probability. To put it differently, it is common to conceptualize this as a Markov model, establishing a probability space by viewing token generation as transitions within a finite automaton, where both states and their transition destinations are regarded as events.

Some NLP researchers might object to applying such a simple characterization to modern LLMs. They might argue that while the above characterization holds true for classical $n$-gram language models (from the era of statistical language models), it does not apply to contemporary LLMs, which are Transformer-based neural language models. This, they would say, is because LLMs do not posit the Markov assumption (where the next word depends solely on the current state, independent of past history); rather, these models capture the complex dependencies of the entire past context (spanning tens of thousands to millions of tokens) via the attention mechanism.

Nevertheless, if we consider that LLMs treat even the ``past history'' in an intuitive sense as part of the ``current state,'' they are ultimately nothing more than colossal finite automata. Assuming there are $m$ types of tokens and the context window includes up to $n-1$ past tokens (i.e., an $n$-gram), the ``entire context from the past to the present'' is represented by $m^{(n-1)}$ states. When the next token is generated in that state and the initial token is discarded, the result corresponds to yet another of the $m^{(n-1)}$ states. Thus, the generation of the next token (and the forgetting of the first token) can be viewed as a state transition within a finite automaton (or a finite probabilistic automaton when token generation employs sampling). Therefore, one may say that it is a \textit{factual} description of one aspect of LLMs to say that they are merely finite automata, albeit with an enormous number of states.%
\footnote{%
This view, of course, holds only for a stateless implementation---that is, an architecture that recomputes the upper layers each time a new token is appended---and does not directly carry over to a streaming implementation, in which the key-value (KV) pairs residing in the upper layers of the $n-1$ past tokens are cached, and when the next token is generated or read in, the internal representation of that token at the upper layers is computed in turn through attention against the KV cache of the $n-1$ past tokens. Suppose now that the context window is saturated: the first of the $n-1$ past tokens, together with its upper layers, is discarded (the forgetting of the leading token), and a new token is appended at the end. Yet the internal representations in the upper layers---numbering $n-1$ times the number of layers---have been affected by the KV cache that resided in the upper layers of the discarded token; in that they inherit those computations, or have had their ambiguities resolved by the context accumulated thus far, they retain a memory of the preceding history. Consequently, the internal state of a streaming-implementation Transformer can possess a number of states exceeding $m^{(n-1)}$ (with an upper bound of $2^{b}$, where $b$ is the total number of bits of internal state retained).%
}
In short, the state space remains finite: the internal representations of a real LLM are not real-valued vectors but finite-precision bit strings, so the number of states they can assume---and hence the number the system can assume as a whole---is finite, and appending further tokens leaves untouched the fact that the Transformer is a finite automaton.

This fact appears to be at odds with the view of language in theoretical linguistics. For Chomskyan syntacticians, it is a central tenet that ``natural language is not a finite automaton.'' Our language is capable of recursive structures. Although the cognitive load varies between center-embedding and tail-recursion---and in the case of the more demanding center-embedding, the limit is often considered to be three or four for most speakers---virtually no theoretical linguist would consider this limit a hard boundary. In other words, from the standpoint of \textit{competence}, the prevailing view is that human language is a mildly context-sensitive grammar (MCSG),
and the upper bound on embedding is restricted by \textit{performance}-level resources (such as short-term memory). If this is the case, the fact that an LLM is a finite automaton (despite possessing an enormous number of states) and the requirement that human language understanding demands the capacity to recognize MCSGs appear irreconcilable under the premise that LLMs understand language to a significant degree. Put differently, there exists a puzzle: how does an LLM, a colossal finite automaton, manage to understand human language, which is purported to belong to MCSGs?

Naturally, the view that LLMs lack a genuine comprehension of language remains widely held. 
To some extent, this paper shares such skepticism; part of the hypothesis advanced herein explicitly questions the theoretical ability of LLMs to parse MCSGs.
Even so, it remains imperative to elucidate the mechanisms from which LLMs derive their evident facility in manipulating natural language today, however that competence may differ from our own.

This paper takes an explicit position on that puzzle. We argue that the two descriptions of an LLM---as a finite automaton and as a grammar-driven interpreter of language---are not competitors but characterizations of a single system at different levels: externally, the LLM is a finite automaton;%
\footnote{%
Finiteness here is not the trivial property common to every digital computer. Any physically realized machine has finite memory and is, in that sense, a finite automaton---even one running a textbook CFG parser. In that case, the finiteness comes solely from the finiteness of the installed memory; the computation itself is naturally described as a pushdown automaton with an unbounded stack. The finite-automaton description of an LLM at issue here is substantive for the opposite reason: the $m^{(n-1)}$ possible contents of the fixed context window themselves constitute the state space, and the next-token distribution depends on nothing but the current state, so the description is given by the model's own definition rather than by its hardware.%
}
internally, the Transformer implements a bounded parser for context-free grammars.%
\footnote{%
The semantic composition that such parsing would naturally support is, in our view, a conjecture layered upon this syntactic hypothesis rather than a part of the position defended here; we return to it among the open problems of \refsec{OpenProblems}.
}
We defend this position by synthesizing four methodologically independent lines of evidence, and then sketch the research program it defines.

\section{Background: Complexity Bounds on Transformers}
\label{sec:MerrillSabharwalTheorem}%
We begin with the first of our four lines of evidence, which also serves as the premise for all that follows: a series of theorems concerning the computational complexity classes of LLMs.

\citet{Merrill2023} proved the following theorem regarding Transformers without Chain-of-Thought (CoT)---namely, those that generate an answer immediately after reading the input---when they possess logarithmic precision (log-precision) with respect to the input length\footnote{This refers to the arithmetic precision (number of bits) of the numerical values used in internal computations. 
The assumption that this is restricted to $O(\log n)$ closely aligns with the settings of practical Transformers.} (hereafter referred to as standard Transformers):

\begin{quote}
Standard Transformers are contained within the complexity class $\mathsf{TC}^0$.
\end{quote}

\noindent where $\mathsf{TC}^0 \subseteq \mathsf{NC}^1 \subseteq \mathsf{P}$.%
\footnote{%
This $\mathsf{TC}^0$ bound and the ``finite automaton'' characterization of \refsec{Intro} are not competing claims but two idealizations of one and the same Transformer. The finiteness argued in \refsec{Intro} concerns a deployed system in which both the context window and the arithmetic precision are bounded; the bound stated here, by contrast, concerns the scaling regime in which precision grows as $O(\log n)$ with the input length and the length is itself unbounded. The two therefore coexist rather than conflict.%
}
CoT is a mechanism proposed by \citet{Wei2022}, wherein a Transformer outputs a sequence of intermediate tokens (prior to outputting the tokens that respond to the task) and utilizes them as its own input. 
This process endows Transformers with a form of recurrence \citep{Merrill2024}, thereby realizing deeper, exploratory reasoning.

The aforementioned theorem indicates that Transformers without CoT cannot---on the widely believed but unproven assumption that $\mathsf{TC}^0 \subsetneq \mathsf{NC}^1$---accurately perform inherently sequential reasoning such as computing the acceptance problem of a finite automaton, which is in general $\mathsf{NC}^1$-hard.
However, the following year, \citet{Merrill2024} proved the theorem below.

\begin{quote}
The computational power of a Transformer that generates intermediate tokens in polynomial steps ($O(n^c)$) as CoT coincides with the complexity class $\mathsf{P}$ ($\mathsf{CoT}(\text{poly}(n)) = \mathsf{P}$).
\end{quote}

\citet{Merrill2024} thereby provided mathematical proof that CoT fundamentally elevates the computational class of Transformers.
The complexity class $\mathsf{P}$ is the set of problems solvable by a Turing machine in polynomial time.\footnote{As a corollary of \citet{Merrill2024}, if the sequence of intermediate tokens is extended exponentially, $\mathsf{NP}$ problems can also be solved. However, this approach would quickly encounter the limitations of the context window.}

\section{A Hypothesis: The Transformer Contains a Bounded CFG Parser}
\label{sec:Hypothesis}%
Building upon the preceding discussion, we attempt to advance the following hypothesis to address the original puzzle: namely, while the sentence generation process of an LLM is a finite automaton, during the process of sentence comprehension, the Transformer behaves as a syntactic parser for context-free grammars. %
In the subsections that follow, we develop this hypothesis through the remaining three lines of evidence, beginning with the second: formal learning theory.%
\footnote{%
A remark on the logical status of this hypothesis is in order. Since a CFG whose derivations are bounded in depth generates a finite language, a bounded CFG parser is itself realizable, in principle, by a finite automaton; the contrast this paper draws---a finite automaton without, a bounded CFG parser within---is accordingly not a contrast of \textit{computational power} but of \textit{algorithmic organization}. In Marr's terms \citep{Marr1982}, the finite-automaton description concerns the input--output map that the system computes, and the bounded-parser description the representations and operations by which that map is computed; what saves the latter from being a mere redescription of the former is that it makes distinguishing, falsifiable predictions, stated explicitly at the end of \refsubsec{BoundedParser}.%
}

\subsection{The Theorem of Identification in the Limit for Languages (and Language Classes)}
The starting point for this hypothesis is the concept of \textit{identification in the limit} for languages (and language classes) proposed by \citet{Gold1967}. This is positioned as one of the formal definitions of the acquisition process between a language and a learner of that language, focusing on the syntactic aspects. This theory consists of a learner (conceptualized as a learning algorithm), a target language $L$, and an infinite sequence of data $i_1, i_2, \dots$ enumerating the sentences of $L$.
At each point $t_n$ in an infinite sequence of time steps $t_1, t_2, \dots$, the learner is provided with the data $i_1, \dots, i_n$ and conjectures a grammar $G_n$. Thus, by time $t_n$, the learner has produced a sequence of conjectures $G_1, \dots, G_n$.

A language $L$ is defined as being \textit{identified in the limit} by a learner if, after some finite step $j$, $G_k = G_j$ for all $k > j$ (convergence of the grammar), and $L$ is generated by $G_k$ (correctness of the grammar). Furthermore, a language class is defined as being identifiable in the limit by a learner if any language $L$ belonging to that class is identified in the limit given a data sequence that satisfies some assumptions. In this theory, the learner does not need to know when its conjecture has reached the correct answer. This corresponds to the situation wherein children ultimately succeed in acquiring a natural language without being consciously aware of when they have completely mastered the correct grammar.

Although \citet{Gold1967} posits the assumption that ``every string occurs at least once'' regarding the infinite data sequence provided, he nevertheless derives the conclusion that ``a language class containing all finite languages and at least one infinite language (a superfinite class) cannot be identified in the limit solely from positive examples (sequences of sentences known to be grammatical).'' For instance, the class of regular languages satisfies this condition, meaning it cannot be identified in the limit solely from positive examples.

Subsequent research demonstrated that for various classes of formal grammars, subclasses subject to certain restrictions can be identified in the limit entirely from positive examples. \citet{Kanazawa1998} proved that in Categorial Grammar (CG), classes where the assignment of syntactic categories to each word in the lexicon is restricted to exactly one (i.e., Rigid Grammar) or to at most $k$ for some natural number $k$ (i.e., $k$-valued Categorial Grammar) are identifiable in the limit from positive examples alone. Additionally, \citet{ClarkEyraud2007} demonstrated that CFGs are identifiable in the limit from positive data by imposing a relatively strong constraint known as substitutability. Subsequently, \citet{Yoshinaka2011} further generalized the CFG learning algorithm of \citeauthor{ClarkEyraud2007} and proved that multiple context-free grammars (MCFGs) can be identified in the limit from positive examples.

MCFG is an extension of CFG proposed by \citet{Seki1991, Seki1993},\footnote{MCFG has been proven equivalent to the Linear Context-Free Rewriting Systems (LCFRS) proposed by \citet{Vijay-Shanker1987} and others; in practice, they are essentially considered to be identical formal grammars.} and subsequent research in formal language theory has revealed that it possesses the most general generative capacity among mildly context-sensitive grammars (MCSGs). MCSGs constitute a grammar class that is strictly more powerful than context-free grammars and strictly less powerful than context-sensitive grammars. This class encompasses prominent formal grammars such as Combinatory Categorial Grammar (CCG), Tree Adjoining Grammar (TAG), Minimalist Grammars, and second-order Abstract Categorial Grammars (ACG). In much of formal syntax, natural language is considered to belong to this class, on the strength of the cross-serial-dependency evidence of \citet{Shieber1985}.

Because MCFG is the most general class among MCSGs, formalisms such as CCG, for instance, can be rewritten into MCFG. Within Gold's framework of identification in the limit, the distributional learning of classical categorial grammars (rigid/$k$-valued CG) by \citet{Kanazawa1998} and of MCFG developed by \citet{Yoshinaka2011} via \citet{ClarkEyraud2007} proceeds solely from positive examples. 

\subsection{The ``Poverty of the Stimulus'' Problem}
\label{subsec:Pos}%
These learning models are predicated on a \textit{text} in Gold's sense---a positive presentation in which every valid sentence of the language appears at least once within the infinite data sequence---and, more strongly, on the contexts requisite for specifying the target grammar appearing exhaustively within the data (a coverage assumption we refer to informally as \textit{ergodicity}). Consequently, scholars from the generative grammar and cognitive science communities have leveled severe criticism against these models. They argue that such models are fundamentally distinct from the human process of acquiring complex grammar within a mere few years from limited, skewed, and sparse input data.
This argument, originating within the generative grammar framework, is known as the ``poverty of the stimulus'' (PoS), a term that first appeared in \citet[p.~34]{Chomsky1980a}.

\citet{Yang2002} analyzes this point mathematically, noting that because the frequencies of words and syntactic structures in natural language follow Zipf's law and exhibit an extreme long-tail distribution, it would take an astronomical amount of time to amass the data necessary for learning to converge within the framework of formal learning theory.
\citet{Berwick2011} further argue that the linguistic stimulus radically underdetermines the mature grammar, and that the domain-general statistical models which appear to close this gap in fact succeed by exploiting accidental surface regularities of the language---high-frequency bigrams and homographs---rather than acquiring the structure-dependent rules at issue.

Thus, the PoS problem has remained a central theme in generative grammar since the 1980s. According to \citet{Thomas2002}, the argument for the poverty of the stimulus has taken various forms over the decades; situated in a contemporary context, it can be summarized as follows.
It is estimated that the volume of data an infant hears by the time they reach three or four years of age---the age by which they have largely acquired the basics of syntactic rules---amounts to approximately 10 to 30 million words, or about 3 to 10 million utterances/sentences.\footnote{A home observation study by \citet{HartRisley1995} reported this to be approximately 13 to 45 million words. A later audio recording study using wearable devices by \citet{Gilkerson2017} confirmed an average of 10,000 to 20,000 words per day---thus, roughly 15 to 30 million words over 4 years, or 1,500 days.}

In contrast, while the MCFG presented by \citet{Yoshinaka2011} demonstrates that grammar learning is possible in polynomial time given a characteristic sample in which every combination of words and contexts appears ``densely,'' it does not consider whether such a characteristic sample is actually contained within the roughly 10 million sentences of a real child's linguistic environment. \citet{ClarkLappin2013} conducted empirical experiments applying \citeauthor{ClarkEyraud2007}'s learning algorithm to natural language corpora such as the Penn Treebank, demonstrating that with a corpus of around 10 million sentences, the model exhibits ungrammatical overgeneration or completely fails to learn. Considering Zipf's law, the corpus size required for the identification in the limit of CFGs/MCFGs is thought to be on the order of billions to tens of billions of words, making it highly implausible to posit this as a model of human language acquisition.

\subsection{Formal Learning Theory and LLM Pre-training}
However, we wish to point out that the learning models of \citeauthor{Kanazawa1998}, \citeauthor{ClarkEyraud2007}, and \citeauthor{Yoshinaka2011} and the pre-training processes of LLMs exhibit a striking correspondence in the following two respects.

First, the volume of data modern LLMs utilize for pre-training is estimated to range from hundreds of billions to a trillion sentences.\footnote{Although the pre-training data for recent frontier models is often kept undisclosed, Meta's Llama 3, an open model, is officially reported to have been trained on 15 trillion tokens. In English-based text, one token roughly corresponds to 0.75 words; thus, 15 trillion tokens equate to approximately 11 trillion words. Given that the average sentence length in recent corpora (such as the 2026 Common Crawl) is roughly 15 to 20 words, we can estimate this to be 11 trillion words divided by 15--20 words per sentence, yielding approximately 550 to 730 billion sentences.}
While this is an amount of text a human would not encounter in a lifetime, it is, conversely, more than enough to clear the sheer data-volume bar that identification in the limit of CFGs/MCFGs requires. One might even say that LLMs have effectively neutralized the data-sparsity problem implied by Zipf's law through sheer data volume.%
\footnote{%
This parallel invites one objection: the identification results of \citeauthor{ClarkEyraud2007} and \citeauthor{Yoshinaka2011} hold only for restricted subclasses---the substitutable context-free and multiple context-free languages---to which natural language, treated as a discrete symbolic system, almost certainly does not belong. Yet substitutability is a constraint on \textit{discrete} categories, under which a symbol belongs to exactly one non-terminal. In a Transformer the corresponding categories are continuous vectors, reshaped through learning, and a single token's representation may encode a superposition of several such categories at once; it is thus far from clear that the discrete substitutability barrier carries over to the continuous setting, for which a precise counterpart of the identification theorems remains to be formulated.%
}

Second, formal learning theory and LLMs share a crucial commonality in their conceptualization of ``parts of speech.''%
\footnote{%
Throughout, we use ``parts of speech'' in an extended, CFG sense---for the non-terminal categories that distributional learning induces, phrasal as well as lexical (formally, the congruence classes of \citeauthor{ClarkEyraud2007})---rather than in the narrower lexical sense of the term.%
} The learning of parts of speech in formal learning theory is a mathematical formulation of the \textit{distributional hypothesis} by \citet{Bloomfield1933} and \citet{Harris1951}, which posits that ``if two words appear in identical surrounding contexts, they possess the same part of speech.''
In the pre-training of LLMs, words with similar co-occurring words in their vicinity are assigned similar vectors. 
This can be regarded as rendering the parts of speech from formal learning theory into continuous distributed representations.

In \citeauthor{ClarkEyraud2007}'s algorithm, after extracting all substrings from the positive samples, if substrings $u$ and $v$ appear in at least one common context $(l,r)$ within the sample (i.e., $lur \in S$ and $lvr \in S$), they are connected by an edge. The connected components of this graph are then learned as non-terminal symbols. Notably, this procedure parallels the masked language modeling task used in training Transformers, though not exactly.%
\footnote{%
Clark and Eyraud's rule turns on exact co-occurrence in a shared context, whereas masked language modeling yields a graded distributional similarity.%
}

These parallels imply that \citeauthor{ClarkEyraud2007}'s formal learning theory---quite independent of its authors' original intentions---illuminates the language acquisition mechanisms of LLMs with notable foresight.
This remains the case even if, as Chomskyan linguists rightly point out, the theory inevitably falls prey to the PoS problem when applied as a model of human language acquisition.

\subsection{What the BabyLM Challenge Shows}
\label{subsec:BabyLM}%
The ``BabyLM Challenge'' \citep{Warstadt2023}, an international competition testing how well language models can learn from the same amount of data as a human child, set the upper limits for human-scale data ranging from 10 million words for the Strict Small track to a maximum of 100 million words.
The best-performing models attain near-human scores on minimal-pair benchmarks. \citet{Lan2026}, on the other hand, have shown that networks trained on corpora comparable in size to a child's input fail to acquire parasitic gaps and across-the-board movement, and that their performance improves considerably once the training data are artificially enriched with instances of these constructions (a response to \citealt{Wilcox2024}, who report that filler--gap dependencies and island constraints are acquired in LLMs; the assessment remains in dispute). It should be added that \citet{Warstadt2023} themselves state that the BabyLM models have yet to reach human-level performance. What the BabyLM Challenge has shown, in other words, is that Transformers do not attain the human grammar from the amount of data that the PoS stipulates. This conclusion, though it may yet be overturned by the advent of new models, is consistent with the consequence of the formal-learning-theoretic estimates of the preceding subsections---namely, that data on the scale of human language acquisition is insufficient for the learning of a bounded CFG.

\subsection{The Hypothesis: LLM as a Bounded CFG Parser}
\label{subsec:BoundedParser}%
In any case, it can be deduced from the identification theorems of \citeauthor{ClarkEyraud2007} that LLMs may, at least in principle, internalize CFG-level parts of speech during the pre-training phase. 
If we assume that the Transformer's embedding layers successfully encode such categorical information, it follows that the model commences its computation for a token sequence starting from a vector representation already imbued with---at the very least---CFG syntactic categories.

The question of whether Transformers can learn CFG production rules remains more difficult to settle. 
This issue is inextricably linked to the mechanisms through which the application of such rules is operationalized within the Transformer's internal architecture. 
Significant insight toward resolving this question is found in the work of \citet{Allen-Zhu2025}, whose elucidation of CFG parsing in Transformers we examine below.

\citet{Allen-Zhu2025} provide an analysis demonstrating how standard Transformers (without CoT), when trained on such grammars, realize CFG parsing through a form of dynamic programming, a process whose underlying mechanics are now becoming clearer. 
Specifically, the model's internal operation corresponding to a production rule such as $C \to A\,B$ is hypothesized to be realized in the following manner:
\begin{enumerate}
\item The information of the non-terminal symbols $A$ and $B$, along with information regarding their respective constituent lengths (token counts), is retained as boundary information in the hidden state vector (at some layer above) of the final token of each constituent.

\item One of the attention heads located at the final token of $B$ uses the information of the ``constituent length of $B$'' contained within its own vector, alongside the mechanism of Rotary Position Embedding \citep[RoPE;~][]{Su2024}. Specifically, by rotating the Query vector based on the constituent length, it precisely skips over other symbols internal to $B$, strongly attends exclusively to the final token of constituent $A$ located directly to the left of $B$, copies that information, and adds it to $B$.%
\footnote{%
\citet{Allen-Zhu2025} establish empirically that hidden states linearly encode non-terminal and boundary information and that the model learns a RoPE-dependent, boundary-based attention pattern; the specific realization described here---in particular, a rotation of the Query keyed to constituent length---is our concrete reconstruction of that mechanism, more detailed than what the source explicitly defines.%
}

\item Once it is determined that the information of both $A$ and $B$ is present within the vector, the feed-forward layer (MLP + non-linear function) functions as a logic circuit, converting and integrating this into the information of the parent node $C$ (as well as the combined constituent length of $A+B$).
\end{enumerate}

In this manner, each layer of the Transformer corresponds to a discrete, bottom-up step in the CYK algorithm (a dynamic programming procedure)---essentially aligning with the depth of the syntax tree---and each production rule is encoded within the feed-forward network of the respective layer.
Furthermore, by integrating information regarding constituent length with the RoPE mechanism, the model effectively mitigates erroneous attention. For instance, in cases where a constituent $A$ is wholly contained within another constituent $B$, the model adeptly avoids incorrectly attending to the internal $A$ and improperly applying a combinatory rule such as $C \to A\,B$.

As mentioned, \citet{Allen-Zhu2025} conducted this experiment using standard Transformers without CoT. This suggests that Transformers are capable of internal CFG parsing even without CoT (i.e., while remaining within the complexity class $\mathsf{TC}^0$). However, as can be predicted from the mechanism, syntax trees whose depth exceeds the number of layers cannot be parsed in theory. Consequently, the computational class of the Transformer itself is not one that can recognize CFGs, but this is simply because the number of layers in a Transformer is fixed.
It is crucial to note that ``not being a computational class capable of recognizing CFGs'' does not mean it is ``incapable of performing (bounded) internal CFG parsing.'' If the number of layers is $d$, sentences whose syntax trees are of depth at most $d$ are recognizable. And this upper bound can be eliminated if CoT is employed.

This bounded/unbounded contrast has a direct antecedent in the formal study of Transformers on hierarchical languages, a literature whose standard entry points are the limitative results of \citet{Hahn2020} on self-attention and the empirical study of Dyck and counter languages by \citet{Bhattamishra2020}. Its closest point of contact with the present hypothesis is \citet{Yao2021}, who show, by explicit construction as well as empirically, that self-attention networks can process $\mathrm{Dyck}\text{-}(k,D)$---the canonical hierarchical language of $k$ bracket types restricted to nesting depth at most $D$---even though Dyck languages of unbounded depth lie beyond the reach of hard-attention Transformers \citep{Hahn2020}. The hypothesis advanced in this paper may be read as the extension of exactly this contrast, from the skeletal setting of bracket languages to CFG parsing at large: what \citeauthor{Yao2021} establish for bounded-depth hierarchical structure in the laboratory case of Dyck languages, we conjecture to be the organizing principle of the Transformer's processing of natural-language syntax.%
\footnote{%
The choice of Dyck languages is suggestive for the hypothesis of this paper. As \citeauthor{Yao2021} themselves note, by the Chomsky--Sch\"{u}tzenberger theorem \citep{ChomskySchutzenberger1963}, every context-free language is obtained as the homomorphic image of the intersection of a Dyck language with a regular language. In the standard construction, moreover, the nesting depth of the Dyck component corresponds to the depth of the derivation tree. Given that the regular component falls naturally on the side of the Transformer qua finite automaton, what remains is the inversion of the homomorphism---the recovery of the bracket skeleton from the surface string---and this is precisely the parsing work carried out by the mechanism described above. To be sure, since the homomorphism may erase symbols, no corollary of the form ``bounded Dyck processing entails bounded CFG parsing'' follows directly. What the theorem supplies is not a proof but a localization---it locates the substance of the present hypothesis in the core task of bracket matching.%
}

Conversely, how does the analytical landscape shift when a CoT process is introduced? 
Recall that CFG parsing operates in $O(n^3)$ time. 
Here, the theorem by \citet{Merrill2024}---demonstrating that a Transformer with CoT can resolve $\mathsf{P}$-complete problems provided a sufficient length of intermediate tokens---takes on central significance. 
Since $O(n^3)$ constitutes polynomial time, CFG parsing squarely occupies the complexity class $\mathsf{P}$. It follows that CFG parsing lies, in principle, within the expressive reach of CoT-equipped Transformers.\footnote{In their comprehensive survey, \citet{Strobl2024} observe that the computational capabilities of Transformers with CoT for $\mathsf{P}$-complete problems inherently extend to parsing problems within class $\mathsf{P}$, though they do not isolate specific grammatical frameworks.}

Turning from the expressive capacity of the architecture to what trained models in fact acquire: the case for Transformers internalizing hierarchical syntactic structure does not rest on \citet{Allen-Zhu2025} alone. Several lines of evidence---methodologically independent of one another---converge on the same conclusion. \citet{Hewitt2019} demonstrate that the hidden states of contextual language models such as ELMo and BERT admit a linear transformation under which Euclidean distances correspond to distances in syntactic parse trees, providing geometric evidence that syntactic structure is encoded in their representations. \citet{Murty2023a} take a behavioral rather than representational approach: they introduce a parameter-free ``tree projection'' method that measures the extent to which a Transformer's input--output behavior can be approximated by a tree-structured computation, and show that Transformers trained on language data are substantially tree-like. A subsequent study by \citet{Murty2023b} further demonstrates that vanilla Transformers, given sufficient training, exhibit ``structural grokking''---a phase transition into hierarchically organized internal computation. Taken together, these results---geometric \citep{Hewitt2019}, behavioral \citep{Murty2023a}, developmental \citep{Murty2023b}, and mechanistic \citep{Allen-Zhu2025}---provide cumulative evidence that Transformers do not merely simulate language as a flat sequence, but internally organize their computations in a manner consistent with hierarchical syntactic structure.

However, it should be noted that the insights of \citet{Allen-Zhu2025} are derived from a mechanistic analysis of Transformers trained on synthetically constructed CFGs. Whether production-scale LLMs pre-trained on natural language corpora operate via identical mechanisms remains an open question that requires further empirical validation. The hypothesis developed in the following sections invokes their results as an existence proof---demonstrating that the Transformer architecture is, in principle, capable of implementing CFG parsing---rather than asserting that all extant LLMs have indeed internalized this specific mechanism.
Whether a given LLM actually abstracts a language's grammar to this sophisticated level, and whether its internally derived CFG mirrors the ``correct'' target grammar, remain empirical questions of the learning process that cannot be guaranteed a priori. Even so, these formal results decisively illustrate that, at least as a theoretical upper bound, CFG parsing lies fundamentally within the computational reach of LLMs. Furthermore, this provides a substantial response to the puzzle posed at the outset of this paper.

What, then, is the empirical content of the bounded-parser hypothesis? Since a bounded CFG parser is finite-state realizable (as noted at the opening of \refsec{Hypothesis}), the hypothesis cannot be distinguished from rival accounts by expressive power; it must be distinguished by its algorithmic-level predictions, at least three of which are implicit in the mechanism just described and deserve explicit statement. First, parsing should fail---abruptly, rather than degrading gracefully---once the depth of the required syntax tree exceeds the number of layers, since each layer corresponds to one bottom-up step of the CYK-style procedure. Second, precisely such failures should be \textit{reparable} by CoT in models specifically trained to exploit intermediate tokens, since CoT supplies the recurrence that the fixed layer stack lacks (\refsec{MerrillSabharwalTheorem}). Third, intermediate representations should exhibit a layerwise correspondence to the stages of the CYK algorithm---constituents of larger span encoded at greater depth---a prediction testable, in principle, by probing methods in the tradition of \citet{Hewitt2019}. These predictions differentiate the hypothesis from what is perhaps its most serious algorithmic-level rival: the ``shortcut'' account of \citet{Liu2023}, on which Transformers learn shallow, parallel simulations of automata that bypass tree-structured intermediate representations altogether. On the shortcut account, one expects neither a failure boundary tied to tree depth, nor a repair by CoT keyed to that boundary, nor a layerwise correspondence to the stages of a parsing algorithm.

\subsection{MCFG Parsing by Transformers}
\label{sec:MCFGparsing}%

In light of the broad consensus in theoretical linguistics discussed in \refsec{Intro}---that human language transcends CFGs and reaches the complexity of MCSGs---merely ascribing CFG parsing capabilities to LLMs appears insufficient as a comprehensive explanation. 
Given that MCFG stands as the most general class within the MCSG family and serves as a natural extension of CFG, the question arises whether Transformers learn the lexical items and grammatical rules of MCSGs---thereby executing MCSG parsing---rather than being confined to CFGs.

Furthermore, can the Transformer's capacity for learning parts of speech and production rules, and for executing parsing, as discussed in the previous section, be extended to the realm of MCFGs? \citet{Yoshinaka2011} generalized the distributional learning algorithm of \citeauthor{ClarkEyraud2007} to propose a learning framework for MCFGs. A defining characteristic of MCFG is that its constituents are represented not as contiguous strings, but as ``tuples of discontinuous spans.'' 
In Yoshinaka's approach, $m$-tuples of substrings ($m$-words) replace single substrings, and multidimensional contexts ($m$-contexts) with multiple ``holes'' replace the single-hole contexts of CFGs. If two $m$-words $u$ and $v$ appear in at least one common $m$-context, they are connected by an edge in the distributional graph. The subsequent procedure follows \citeauthor{ClarkEyraud2007}, where connected components of $m$-words are identified as non-terminal symbols.

Intriguingly, the masked language modeling task---where Transformer-based models predict multiple [MASK] tokens---exhibits a significant, albeit inexact, parallel to Yoshinaka's learning algorithm. Specifically, both frameworks focus on identifying which combinations of lexical units can be substituted into multiple holes within a given global context. Since the advent of BERT, it has been standard practice to randomly replace approximately 15\% of input tokens with [MASK]. For a 20-word sentence, this results in an average of three holes. The parallel with the $m=3$ case of an $m$-MCFG is, however, only suggestive: the [MASK] positions are random tokens, not the tuples of discontinuous constituent spans that an MCFG non-terminal comprises.

Regarding the internal realization of production rules, we conjecture---going beyond the results of \citet{Allen-Zhu2025}---that their RoPE-based CFG mechanism could, in principle, be extended to MCFG; we sketch this extension below as a testable proposal, not as an established result. While the CFG model focuses on attention between immediate neighbors, it can be generalized to gather information across multiple, distant spans. First, for a non-terminal symbol spanning disjoint intervals $([i,j], [k,l])$, its categorical data and the intervening gap length are encoded at the rightmost token ($l$). Second, coordinated attention heads perform a multi-layered verification: Head 1 uses RoPE to verify the immediate boundary ($k-1$), while Head 2 employs a deeper RoPE rotation to locate and retrieve information from the distant boundary ($j$). Finally, the MLP operates as a multi-variable logical AND-gate. It fires only when all heads confirm their respective boundaries, thereby generating a vector for a new non-terminal symbol with a complex tuple structure and writing it into the residual stream.

Despite this theoretical potential, one empirical probe points to a limitation, at least under its own conditions. \citet{Wang2023} tested whether Transformers---small models trained from scratch on synthetic formal languages---can learn mildly context-sensitive languages, including MCFGs. Their study reported that while Transformers can process MCFG-recognizable patterns---such as the MIX language (which requires equal counts of $a, b,$ and $c$) and $O_2$ (which exhibits cross-serial dependencies)---with near 100\% accuracy within the scope of the training data, their performance collapses to near-random levels when faced with longer strings or deeper syntax trees (out-of-distribution).

It is worth noting that \citeauthor{Wang2023}'s experiments employ Transformers without CoT. When juxtaposed with the computational implications of \citet{Merrill2024}, the question of how MCFG parsing scales under CoT-augmented Transformers presents itself as a compelling subject for further investigation. One must remain mindful, however, that \citeauthor{Merrill2024}'s theorem furnishes only a theoretical upper bound; it offers no guarantee that CoT-augmented Transformers will succeed at MCFG parsing in practice.

These findings are consistent with the view that Transformers, rather than acquiring a generalized MCFG parser, approximate MCSG-generated strings using a bounded CFG-like mechanism. Whether dealing with string copying or cross-serial dependencies, any MCSG with a fixed limit on recursion depth is mathematically equivalent to a CFG. For instance, patterns like $a^n b^n c^n$ can be expanded into finite CFG production rules if $n$ is bounded. The following example shows the case of $n \leq 3$:
\begin{eqnarray*}
S &\to& abc \\
S &\to& aabbcc \\
S &\to& aaabbbccc
\end{eqnarray*}
The Transformer's failure at $n \geq 4$ (e.g., $aaaabbbbcccc$) suggests that it may have merely ``memorized'' a finite set of rules up to a specific depth, rather than internalized the underlying recursive principle.
This reading is consistent with the systematic study of \citet{Deletang2023}, who locate a range of neural architectures on the Chomsky hierarchy by testing length generalization on tasks graded by that hierarchy, and find that Transformers fail to generalize reliably even on several tasks below the context-free level---where recurrent architectures augmented with stack or tape memory fare markedly better. Their results corroborate the view that \citeauthor{Wang2023}'s finding instantiates a general limitation rather than an artifact of one experimental setting; at the same time, they complicate the specific inference from failure at $n \geq 4$ to the memorization of a bounded \textit{CFG} rule set, since the length-generalization failures they document are not confined to the supra-context-free levels of the hierarchy.

Thus, the ``language understanding'' manifested by LLMs may be best characterized as an immensely vast, but ultimately bounded, CFG parsing table.
Conversely, taking into account that advanced LLMs appear to execute sophisticated semantic operations at the constituent level, it is difficult to maintain that their internal processing is restricted to mere finite-state or regular language approximations---at least insofar as current evidence indicates.

A methodological observation is in order regarding the asymmetry between the two empirical pillars of the argument advanced in this section. The analysis of \citet{Allen-Zhu2025} constitutes an existence proof: by demonstrating a single concrete mechanism by which a Transformer can implement bounded CFG parsing, they establish that such parsing lies within the architecture's reach. A single positive instance suffices to discharge the claim. The study of \citet{Wang2023}, by contrast, constitutes a single failed attempt to demonstrate that Transformers can acquire MCFG parsing in a generalizable manner. Their negative result is empirically suggestive but, on its own, logically inconclusive: the proposition that Transformers can in principle acquire generalizable MCFG parsing has not been refuted, only left unconfirmed under the specific experimental conditions they examined. Consequently, the bounded-CFG characterization adopted in this paper should be understood as the most parsimonious account compatible with the currently available evidence, rather than as a position established with the same logical force as the existence proof for bounded CFG parsing.
Parsimony must, moreover, be weighed against live alternatives---most pointedly the shortcut account of \citet{Liu2023}---and the distinguishing predictions stated at the end of \refsubsec{BoundedParser} indicate where that adjudication is to be sought. Future investigations---employing CoT, alternative architectural components, larger scales, or richer training signals---may yet succeed where \citeauthor{Wang2023}'s setup did not, in which case the picture sketched here would require corresponding revision.

\subsection{Resolving the Puzzle}
\label{subsec:ResolvingPuzzle}%
Let us now synthesize the overarching picture of this hypothesis: An LLM receives a sequence of tokens within its context window and converts them into a sequence of embedding vectors; it is posited that these vectors contain information corresponding to CFG parts of speech (acquired via distributional learning). Next, by executing an internal loop (that may also invoke CoT when the depth of the structure exceeds the number of layers), the Transformer solves the CFG parsing problem, which requires polynomial time $O(n^3)$. 
If---as we conjecture, but do not here defend---semantic composition proceeds in tandem with this parsing, the meaning of the entire sentence is thereby computed; what such a compositional process would look like is deferred to the first of the open problems in \refsec{OpenProblems}. Subsequently, after integrating pragmatic information and contextual intent, the LLM determines and outputs the next token via a probability distribution in order to externalize (manifest) its own ``understanding.''

At this point, we arrive at a clear answer to the puzzle presented at the outset.
Seen from without, an LLM is, fundamentally, nothing more than a colossal finite automaton. However, seen from within---within the function determining its state transitions---the parsing of context-free grammars (and, on the further conjecture just noted, the semantic composition it supports) is, on the present hypothesis, being executed; the LLM determines the next token using the internal representations obtained as a result. While the superficial behavior of ``sentence generation'' intended to manifest understanding can be adequately described by a finite automaton, this external framework is in no way contradictory to the fact that complex syntactic---and possibly semantic---computations are being performed internally.

This hypothesis offers a unified and coherent account of why LLMs possess such striking facility with natural language. It posits a two-fold mechanism: first, the identifiability of CFGs in the limit enables LLMs to acquire a lexicon via distributional learning during pre-training; second, the computational demands of CFG parsing are natively manageable by Transformer architectures up to bounded depths.
For derivations whose depth exceeds these limits, the model can resort to CoT, as noted above; what remains without guarantee, as the preceding subsection has shown, is parsing beyond the CFG class. %

\section{Conclusion}
The position we have defended in this paper---the hypothesis that an LLM is, viewed from without, a finite automaton, while harboring within the function governing its state transitions a bounded parser for context-free grammars---offers a conceptual frame within which the two prevailing and seemingly irreconcilable characterizations of LLMs can both find their place. To those who, following \citet{Bender2021}, insist that LLMs are nothing more than stochastic parrots, the external description as a finite automaton is granted in full; to those who insist that LLMs perform genuine inference, the internal description as a bounded CFG parser is likewise granted.
What our hypothesis denies is not either characterization individually, but the assumption that they stand in opposition---an assumption already dissolved, at Marr's levels, in \refsubsec{ResolvingPuzzle}.

The case for this hypothesis rests not on any single line of inquiry but on the convergence of four methodologically independent research traditions, each addressing the question of what LLMs can and cannot do from a different angle. The complexity-theoretic results of \citeauthor{Merrill2023} delineate the formal computational classes accessible to Transformers with and without CoT. The formal learning theory developed from Gold through \citeauthor{Kanazawa1998}, \citeauthor{ClarkEyraud2007}, and \citeauthor{Yoshinaka2011} clarifies what grammars can in principle be acquired from positive data, and on what scale. The mechanistic analysis of \citeauthor{Allen-Zhu2025} furnishes an existence proof that the Transformer architecture can implement bounded CFG parsing through a concrete, RoPE-based dynamic-programming mechanism. The empirical investigation of \citeauthor{Wang2023}, conversely, constitutes a single failed attempt at demonstrating MCFG-level generalization in Transformers---suggestive, but, in light of the logical asymmetry between existence proofs and negative empirical findings, neither a refutation of the underlying proposition nor a foreclosure of future possibilities. Taken together, these four traditions converge on the picture our hypothesis articulates: that present-day LLMs, with or without CoT, are best understood as bounded CFG parsers.
This picture remains open to revision---and indeed invites it---should future work, by means of architectural innovation or richer training signals, succeed in eliciting genuine MCFG generalization where \citeauthor{Wang2023}'s setup did not.

We emphasize the deliberately syntactic scope of this claim: all four lines of evidence concern syntactic structure, and whether---and how---semantic composition accompanies the parsing so established is posed below as the first of our open problems (\refsec{OpenProblems}), not asserted as part of the position.

The PoS critique of \refsubsec{Pos} remains fully in force against the claim that LLMs themselves constitute models of human language acquisition (and against the claim that LLMs have rendered linguistics obsolete).%
\footnote{%
The most prominent statement of this claim is \citet{Piantadosi2023}. What that argument refutes, however, extends no further than the strong necessity claim, advanced by parts of the generative tradition, that a certain family of innate principles is indispensable to the acquisition of linguistic competence---in \citeauthor{Piantadosi2023}'s own formulation, the observation that ``none of the principles and innate biases that those who work in that tradition have long claimed necessary'' needed to be built into the models. The linguistic capability of current LLMs may fairly be said to have shaken this necessity claim. Yet a refutation of the necessity claim does not yield the conclusion that Chomsky's approach has been refuted. For what the PoS argument interrogates is human language acquisition from human-scale data; a linguistic capability achieved on data larger by orders of magnitude---and, as the hypothesis of this paper suggests, possibly by a mechanism different from the human one---offers no direct answer to that question. The position of this paper is reducible to neither pole of this controversy: it grants the empirical facility of LLMs that so impressed \citeauthor{Piantadosi2023}, while explaining that facility by a mechanism---bounded CFG parsing---that stops short of the MCSG-level competence which the generative tradition ascribes to human learners.%
} An account of the process of converging on the adult grammar from a mere few million sentences of skewed input is not forthcoming from the current LLM paradigm (\refsubsec{BabyLM}). The argument of this paper suggests, however, that the same lens of formal learning theory should be directed at theoretical linguistics itself. From the literature on formal learning theory, an asymmetry emerges: the Move operation of Minimalism engenders a divergence between phonological and syntactic structure, and thereby explodes the search space of grammar induction from phonological structure (a problem conjectured to be at least $\mathsf{NP}$-hard), whereas CCG, with its local combinatory rules and its one-to-one correspondence between syntactic and semantic types (syntax-semantics transparency), permits grammar induction from less data when learning is accompanied by semantic representations \citep{Zettlemoyer2005, Kwiatkowski2010, Kwiatkowski2012}. A defense of this asymmetry lies beyond the scope of this paper; we intend to take it up in a separate study. What must be noted here is that the asymmetry gives rise to an unresolved tension with the hypothesis of the present paper. Since the applicative fragment of CCG, that is, the fragment employed in CCG parsing, is bounded in the depth of its types and hence weakly equivalent to CFG \citep{BGS1960}, if an LLM harbors a bounded CFG parser, then the compositional principles that underwrite CCG's data efficiency---syntax-semantics transparency and strictly local composition---should, in theory, lie within its reach. Nevertheless, the pre-training of LLMs requires data exceeding the human linguistic environment by orders of magnitude, and no sign has yet been found that these compositional principles are realized. The elucidation of this disconnect may fairly be counted among the open problems set out in the next section.

\section{Open Problems: A Research Program}
\label{sec:OpenProblems}%
The preceding discussion has advanced a single working hypothesis: that the deep language-understanding ability of modern LLMs is achieved through bounded CFG parsing. The hypothesis is deliberately minimal---restricted to syntax, bounded in depth, and confined to the CFG level. Each aspect on which the hypothesis remains silent therefore poses a question of its own. How are the semantic composition that this paper has left at the level of conjecture, and indeed pragmatic computation, carried out within the Transformer? Is the CFG-parsing mechanism, so far established only as an existence proof, in fact harbored by production-scale LLMs pre-trained on real text? Can the CFG ceiling be raised to MCFG by extending the attention mechanism? If, as a consequence of the PoS critique, the syntax-semantics transparency of, for example, CCG captures the core of the mechanism of human language acquisition, what would be the neural implementation that realizes it---together with the type-theoretic semantics it carries with it? And if comprehension requires computation at the CFG level or above, why does a finite automaton suffice for generation? We list these below as the open problems that arise naturally should the hypothesis of this paper prove sound.

\begin{description}
\item[The mechanism of semantic computation in LLMs] If the internal mechanism of an LLM differs from that of human language understanding, then how exactly does an LLM carry out semantic computation? If our hypothesis is correct and the computation performed within the Transformer is (a continuous version of) CFG parsing, it is natural to suppose that semantic computation is carried out in tandem with it. In particular, if CFG parsing is not discrete but continuously computes information encompassing a distribution or mixture over parses, what kind of process is the semantic composition that accompanies it?
As for semantic composition that proceeds via a CFG, an established route already exists in the tradition of Abstract Categorial Grammar (ACG): a CFG can be encoded within an ACG, and Montague-style semantic composition can then be derived in the form of a homomorphism from abstract terms to semantic representations \citep{deGroote2001ACG}. An interesting question is what the continuous counterpart of this discrete skeleton---a structure-preserving map on a continuous space, taking the place of the homomorphism---would be.

\item[The mechanism of pragmatic computation in LLMs] Recent LLMs are acquiring the ability to handle even the circumlocutions and irony latent in a prompt; how do they perform such pragmatic computation? In the pragmatics of theoretical linguistics, pragmatic inference is customarily situated downstream of semantic composition (or in a separate module); and although there are positions that bring pragmatic computation into the grammar---\citet{ChierchiaFoxSpector2012} treating scalar implicature as a grammatical phenomenon, for instance---there is little prior work in which pragmatic computation runs in parallel with syntactic and semantic computation, mechanistically inseparable from them, within one and the same attention mechanism. Should this prove to be realized in LLMs inside the very attention mechanism that performs syntactic and semantic computation, it would pose a challenge to the conception of pragmatics in linguistic theory itself.

\item[Empirical verification of the CFG-parsing mechanism] The contribution of \citeauthor{Allen-Zhu2025} is an existence proof that a Transformer can implement a bounded CFG parser. The next question is to establish, by means of probing and related techniques, whether an LLM pre-trained on real text---rather than on automatically generated CFG trees---in fact harbors a RoPE-based mechanism (or a counterpart of it), and to measure how far up the refined hierarchy from CFG to MCFG/MCSG it reaches. This is the task of converting an existence proof into an empirical claim about actual systems.

\item[Raising the expressive power of the attention mechanism] The experiments of \citeauthor{Wang2023} constitute, in our view, a fascinating first probe of MCFG-level generalization in Transformers; yet what they demonstrated is strictly that MCFG-level generalization was not obtained under one particular setting of a standard Transformer. Might it be that accommodating the several discontinuous boundaries carried by an MCFG tuple lies beyond the reach of standard pairwise attention, yet within that of the \textit{higher-order attention} proposed by \citet{Sanford2023}? \citeauthor{Sanford2023} formally examine the relationship between the ``order'' of attention---the number of elements made to interact at once---and expressive power, and the efficient training of such tensor attention has since been addressed by \citet{Cao2024}; would this extension make it possible to raise the ceiling on the expressive power of the Transformer architecture from CFG to MCFG?

\item[The neural implementation of CCG] If the syntax-semantics transparency of CCG captures the essence of the mechanism of human language acquisition and understanding, what would its physical---that is, neural---implementation be? If there is a neural mechanism that realizes the local combinatory rules and syntactic types at the core of CCG, together with the syntax-semantics transparency between these and the semantic computation discussed below, is it an architecture continuous with the present-day Transformer, or an altogether independent mechanism?

\item[The neural implementation of type-theoretic semantics] Does the type-theoretic semantics that CCG (presumably) carries with it---Montague semantics, or a more expressive type-theoretic semantics---admit a neural implementation; or is what human beings actually carry out in their heads a more distributed computation, of a constitution different from type-theoretic representation and computation? If the latter, is the one an approximation of the other, or are they fundamentally different computations? Attempts at a compositional semantics grounded in distributed representations already exist---the compositional distributional semantics of \citet{Coecke2010}, among others---yet their relation to higher-order-logical and type-theoretic semantics remains unresolved. This problem could constitute a new program in semantics, one spanning both theoretical linguistics and neural language processing.

\item[Is a finite automaton enough for sentence generation?] The ``fact'' that LLMs are, externally, finite (probabilistic) automata suggests that, even if the ``understanding'' of language requires parsing of CFG-level (or higher) complexity, a finite automaton suffices for the generation of sentences. This is, in a sense, a satisfying conclusion: when one speaks, one is free to set for oneself the upper bound on the syntactic and semantic complexity of one's own utterance. Yet if so, does it follow that ``the capacity to compute grammar classes at or above CFG'' applies only in the direction of language understanding? And---as a more intriguing hypothesis---given that, under present architectures, whether an LLM has understood a given sentence is exhibited solely through its behavior, that is, through the token sequence it generates, does this mean that while the comprehension of a sentence requires parsing of CFG-level (or higher) complexity, the manifestation \citep{Dummett1976} of that comprehension is served well enough by a finite automaton?
\end{description}

These are not isolated questions but interrelated ones, and each has a reach that spans both LLMs and theoretical linguistics. Viewed as a whole, the research program they jointly plot out reveals the two disciplines to be no longer rivals but fields in which the findings of each deepen those of the other. In this new interdisciplinary area there lies, one may fairly say, a wealth of compelling problems for the next generation of language research to take up.

\begin{acknowledgments}
This work was supported by JST CREST Grant Number JPMJCR2565, Japan, and JSPS KAKENHI Grant Number JP23H03452, Japan.
In preparing this manuscript, the author used a large language model assistant (Claude, Anthropic) to translate the author's Japanese drafts into English and to check bibliographic details against the cited originals; some passages of the English text were drafted jointly by the author and the assistant through discussion.
The author reviewed and approved all content and takes full responsibility for it, including the accuracy of every citation.
\end{acknowledgments}

\bibliographystyle{compling}
\bibliography{MyLibraryX9}

\end{document}